\documentclass[letterpaper]{article}
\usepackage[preprint]{aaai2027}

\usepackage{amsmath,amssymb}
\usepackage{multirow}
\usepackage{booktabs}
\usepackage{colortbl}
\usepackage{tabularx}

\usepackage[hyphens]{url}
\usepackage{graphicx}
\usepackage{natbib}
\usepackage{caption}
\newcommand{\shd}{$^{\dagger}$}
\newcommand{\noshd}{\hphantom{$^{\dagger}$}}
\newcommand{\rowband}{\rlap{\color{gray!15}\rule[-\arraystretch\dp\strutbox]{\textwidth}{\arraystretch\dimexpr\ht\strutbox+\dp\strutbox\relax}}}

\title{PORT: Plug-In Capability Transfer Across Model Families}
\author{
    Wei Zhai\textsuperscript{\rm 1}\thanks{Equal contribution.},
    Xiang Liu\textsuperscript{\rm 2}\footnotemark[1],
    Ziwei Li\textsuperscript{\rm 3},
    Yilong Fan\textsuperscript{\rm 4},\\
    Rui Qian\textsuperscript{\rm 1},
    Qiang Huang\textsuperscript{\rm 1},
    Lemao Liu\textsuperscript{\rm 1}\corresponding,
    Dejing Dou\textsuperscript{\rm 1,5}
}
\affiliations{
    \textsuperscript{\rm 1}College of Computer Science and Artificial Intelligence, Fudan University, China\\
    \textsuperscript{\rm 2}School of Electrical and Information Engineering, Tianjin University, China\\
    \textsuperscript{\rm 3}King Abdullah University of Science and Technology (KAUST), Saudi Arabia\\
    \textsuperscript{\rm 4}School of Computer Science and Technology, Tianjin University, China\\
    \textsuperscript{\rm 5}BEDI Cloud
}

\begin{document}

\maketitle

\begin{abstract}
Can a capability learned by one language model be transferred to a different model family and used there without retraining? Cross-family transfer typically requires retraining the target model, constructing a separate converter for each pair of models, or relying on a shared output space. We present \textbf{PORT}, which packages a capability as a self-contained, plug-in module rather than as behavior fused into a host model. Built once, the module produces predictions directly in a frozen target model's own output space through a parameter-free procedure called \emph{predictive-space realization}; with no target-side training and no per-pair connector, the same module plugs unchanged into models of different sizes, architectures, and families. Across twelve frozen targets from four model families, two fixed biomedical modules reduce perplexity on all 24 module--target pairs. On the 18 pairs with different vocabularies, perplexity falls by 56.65\% on average, and PORT outperforms both target-specific LoRA and DAPT on 14 of the 18 pairs. Across two target families outside its own, a single safety module reduces the mean attack success rate on harmful WildJailbreak prompts from 15.20\% to 2.83\%. These results demonstrate that a model capability can be packaged as a portable module---learned once and reused across otherwise unrelated models.
\end{abstract}

\section{Introduction}

Language-model capabilities are usually inseparable from the models in which they are acquired: domain expertise, behavioral constraints, and task-specific skills are written into a model's parameters, its representations, or adaptation modules built for that particular model. When the model is replaced---by a larger checkpoint, a newer release, or another provider---the capability must be produced again, so maintaining $C$ capabilities over $N$ models costs $C \times N$ adaptations. This traps capabilities inside individual models and raises a basic question: can a capability acquired with one language model be detached from its host and transplanted to another model family, to function there without retraining?

Existing ways of moving a capability differ in what object is transferred, and each ties it to some property of a specific model. Parameter-efficient adaptation yields an artifact presupposing a particular layer structure, parameter shape, and representation space. Cross-model control signals---logit shifts, parameter deltas, learned representation converters---transport a difference defined relative to the models they were fitted between, so an unrelated design still needs a per-pair converter or anchor set. External memory stores evidence rather than an executable capability, and even executable variants remain bound to one predictive space. Missing is a standalone module that holds a capability by itself and attaches, unchanged, to heterogeneous frozen models.

We study this missing object as \emph{cross-family capability transfer}: given a capability module acquired once, make its behavior available on heterogeneous frozen targets---parameters never updated, no connector trained per pair, one fixed module serving targets of different scales, architectures, and families. The obstacle is that module and target predict in native output spaces that differ in size, granularity, and in which surfaces they can emit at all; the module's behavior must therefore be re-expressed as a valid distribution in the target's own output space, composing with the target.

Our approach, PORT, separates how a capability module is acquired from how it is realized on a target. A capability is a self-contained conditional predictor---a frozen module carrying no parameter, hidden state, or index tied to any future target---realized by a parameter-free procedure, \emph{predictive-space realization}. Module and target keep their own inputs and internal state, synchronizing only through the generated text; at each step the module's predictive distribution is projected into a shared, model-agnostic alignment space, read out over the target's entire output space, and composed with the target's own. Nothing is learned on either side, and the framework is agnostic to how the module is produced.

Two fixed biomedical modules, PORT-Q and PORT-L, reduce perplexity on all 24 module--target pairs across GPT-2, Qwen2.5, Llama-3.2, and Gemma-2. Their average reductions across twelve targets are 59.3\% and 57.7\%, respectively, compared with 50.2\% for LoRA and 42.9\% for DAPT. Across the 18 cross-vocabulary pairs, the mean reduction is 56.65\%. On two targets outside its own family, a single safety module lowers the mean attack success rate on harmful WildJailbreak prompts from 15.20\% to 2.83\%. A capability can thus be a portable artifact, not a component welded to one family.

This paper makes three contributions.
\begin{itemize}
    \item \textbf{A problem.} We formulate cross-family capability transfer---reusing one fixed module across heterogeneous frozen models with no target-side training or per-pair connector.
    \item \textbf{A method.} We introduce predictive-space realization, a parameter-free procedure re-expressing a foreign module's behavior, through a model-agnostic alignment space, as a distribution over a frozen target's entire output space.
    \item \textbf{Evidence.} Two capabilities transfer across frozen targets without target-side training. In the biomedical task, PORT beats both target-specific LoRA and DAPT on 14 of the 18 cross-vocabulary pairs.
\end{itemize}

\section{Related Work}

\subsection{Domain Adaptation and Model Alignment}

A domain capability is standardly installed by optimizing a single host:
domain-adaptive pretraining rewrites its parameters \citep{gururangan2020dapt},
while parameter-efficient variants
\citep{li2021prefix} yield
artifacts that presuppose the host's layer structure and representation space.
Retrieval augmentation leaves the host frozen
\citep{ram2023incontext} but supplies
evidence the host must re-interpret; pretrained plug-in memories
\citep{cao2025memorydecoder} make the external component an executable predictor, yet
one that composes only with hosts already sharing its predictive space.

Behavioral alignment follows the same pattern. Training-time methods
\citep{rafailov2023dpo} write the
constraint into each backbone anew, while inference-time
control---prompting \citep{xie2023selfreminder}, activation-level intervention
\citep{wang2025surgical}, reward-guided decoding
\citep{khanov2024args}, and post-hoc response
revision \citep{ji2024aligner}---is defined in one model's activation space,
couples an auxiliary scorer to its output space, or edits finished text rather
than composing with the target's predictive behavior. In all these settings, a
capability comes into existence inside a particular model and remains there.

\subsection{Cross-Model Transfer and Output-Space Realization}

Moving a capability between models has taken three carriers. Parameter-space
methods---task arithmetic \citep{ilharco2022editing}, weight merging
\citep{yu2024language}, ported adapters \citep{wang2024textit}---transport an
offset that is meaningless outside its native parameterization, and
representation stitching relies on anchors per model pair, transporting a
direction in some model's hidden space \citep{moschella2022relative}. Closest
to our setting, composition in output space contrasts or fuses predictions
within one shared output space \citep{shen2024learning} or, when spaces
differ, operates on completed generations or distills behavior back into the
target \citep{wan2024knowledge}; cross-model control \citep{wu2024cmc} reuses
one small model's output-level shift across targets, yet it transports a
difference between two models, through per-pair correspondences covering the
target's output space only in part.

How one model's distribution can be expressed in another's output space at all
has three answers: exploit the units the two spaces happen to share
\citep{huang2024deepen,xu2024eva}, whose reach ends where the resemblance
does; train new parameters for each space to be reached
\citep{minixhofer2024zett,minixhofer2025alm}; or re-express the predictor
exactly, symbol by symbol \citep{phan2025exactbyte,vieira2025characters}, at
the price that every model descends to the symbol level, repaid per model. PORT instead makes
the capability itself the portable object: a self-contained module whose
prediction is projected once into a model-agnostic space and read out over
each frozen target's entire output space---no target-side training, no connector
trained per pair, and the target still decoding in its own units at its own
rate.

\section{Methodology}

At each decoding step, a capability module and a target model read the same text and predict the next token. Their tokenizers may split even a single word differently. PORT converts the module's prediction into a table of byte probabilities, uses that table to score tokens in the target vocabulary, and mixes the resulting distribution with the target's own prediction.

Let $w$ be the text generated so far. The module $m$ reads $\mathrm{enc}_m(w)$ and predicts $p_m(\cdot \mid w)$ over its vocabulary $\mathcal{V}_m$. The frozen target $f$ reads $\mathrm{enc}_f(w)$ and predicts $p_f(\cdot \mid w)$ over $\mathcal{V}_f$.

\subsection{Capability Module Acquisition}

One way to acquire a capability is to train a compact autoregressive module $p_m(\cdot \mid c;\phi)$ on continuations that exhibit it. Given context--continuation pairs $\mathcal{D}_{\mathcal{C}} = \{(c_i, v_i)\}$, the module learns to match a reference distribution $p^{\ast}$ by minimizing
\begin{equation}
\phi^{\ast} \;=\; \arg\min_{\phi}\; \mathbb{E}_{c \sim \mathcal{D}_{\mathcal{C}}} \Big[\, \mathrm{KL}\big(p^{\ast}(\cdot \mid c)\,\big\|\, p_m(\cdot \mid c;\phi)\big) \,\Big].
\label{eq:acquire}
\end{equation}
A domain reference counts continuations in the nearest stored contexts, weighting each by a Gaussian kernel $\kappa$ on contextual representations, giving
$p^{\ast}(v \mid c) \propto \sum_{(c_i, v_i) \in \mathcal{D}_{\mathcal{C}}} \kappa(c, c_i)\, \mathbf{1}[v_i = v]$.
Observed continuations can also supply supervision. For behavioral safety, the training examples are responses from curated safe interactions.

The nearest-context reference assigns mass only to continuations observed among the retrieved neighbors. This sparse support lets us evaluate Eq.~\eqref{eq:acquire} without truncating the reference distribution. The reference and its retrieval index are used only during acquisition.

After training, we freeze $\phi$. At inference, the module takes its own encoding of $w$ and returns a distribution over $\mathcal{V}_m$. Each model maintains its own hidden states. A new target needs only the module's predicted probabilities and the byte representation of its vocabulary.

\subsection{Predictive-Space Realization}
\label{sec:realization}

The operator $\mathcal{R}_f : \Delta(\mathcal{V}_m) \to \Delta(\mathcal{V}_f)$ converts a module prediction into a distribution over target tokens. It has two requirements. \textbf{Coverage (C1)} gives every target token with a valid surface positive probability under the converted distribution. A \textbf{fixed interface (C2)} lets different targets reuse the same projection of a given module prediction.

Matching tokens by surface illustrates why both requirements matter. A target token absent from the module vocabulary receives no mass under exact token matching. An exact symbol-level predictor can score such a surface, but must marginalize the module over tokenizations consistent with the queried string \citep{phan2025exactbyte,vieira2025characters}. PORT instead computes one table of byte probabilities that can be read at any target's token boundaries.

\paragraph{A model-agnostic alignment space.}
We represent each token by the UTF-8 bytes it contributes to the text, its \emph{surface}. The byte alphabet $\Sigma$ has $|\Sigma| = 256$ elements. We add a termination symbol, $\bar{\Sigma} = \Sigma \cup \{\bot\}$, and fix a horizon $L$ ($L \le 16$). The surface map represents each token as a sequence of at most $L$ symbols from $\bar{\Sigma}$. Let $\mathcal{A}$ be the set of these sequences. For vocabulary $\mathcal{V}_g$, we tabulate the map
\begin{equation}
\sigma_g(v) = \big(\sigma_{g,1}(v),\ldots,\sigma_{g,k_g(v)}(v)\big) \in \mathcal{A},
\label{eq:surface}
\end{equation}
where $k_g(v)\le L$ is the encoded length and $\sigma_{g,j}(v)$ is the symbol at position $j$. We compute this map once per vocabulary. The operator factors as $\mathcal{R}_f = \mathrm{N}_f \circ \mathrm{S}_f \circ \Pi$. The projection $\Pi$ uses only the module's vocabulary and prediction. Scoring $\mathrm{S}_f$ and normalization $\mathrm{N}_f$ use the target's vocabulary.

\paragraph{Projection.}
We first calibrate the module's prediction at temperature $\tau$, giving $p^{\tau}_m(v \mid w) \propto p_m(v \mid w)^{1/\tau}$. We then add the probabilities of all module tokens that map to the same encoded sequence $a$ to obtain
\begin{equation}
\nu(a \mid w) \;=\; \sum_{v \in \mathcal{V}_m} \mathbf{1}\big[\sigma_m(v) = a\big]\; p^{\tau}_m(v \mid w),
\label{eq:pushforward}
\end{equation}
where $\nu$ has support on at most $|\mathcal{V}_m|$ sequences. For example, if no module token begins with a given target token's bytes, summing over the matching prefixes in $\nu$ gives zero. Yet the module may assign substantial probability to each of those bytes at the corresponding positions.

We build one probability distribution per position. Let $M_j(u\mid w)$ be the total mass under $\nu$ of encodings that contain symbol $u$ at position $j$. Its row sum $Z_j=\sum_u M_j(u\mid w)$ is the mass of encodings that supply a symbol there. Normalizing the row and smoothing it gives
\begin{equation}
\mu_j(u \mid w) = (1-\epsilon)\frac{M_j(u\mid w)}{Z_j}
                    + \frac{\epsilon}{|\bar{\Sigma}|},
\label{eq:projection}
\end{equation}
with a uniform row if $Z_j=0$. The table has one row for each $j = 1,\dots,L$ and one column for each $u \in \bar{\Sigma}$. Smoothing with $\epsilon = 10^{-6}$ makes every entry positive. Targets receiving the same calibrated module prediction can reuse the table, which contains $L\,|\bar{\Sigma}| \approx 4.1$K entries at the maximum horizon.

\paragraph{Scoring and read-out.}
To score the target token \texttt{play}, PORT looks up \texttt{p}, \texttt{l}, \texttt{a}, and \texttt{y} in successive rows of the table. The same table supplies scores for other target tokens, even if the module and target assign different token IDs to the same bytes.

Let $J_f(y)$ index the encoded positions used to score token $y$. For a nonempty $J_f(y)$, we add the log-probabilities at these positions and use their count to scale the sum, giving
\begin{equation}
s(y\mid w) = |J_f(y)|^{-\gamma}
  \sum_{j\in J_f(y)} \log\mu_j(\sigma_{f,j}(y)\mid w),
\label{eq:score}
\end{equation}
where $\gamma\in\{0,\tfrac12,1\}$. At $\gamma=0$ each position contributes its full log-probability. At $\gamma=1$ the score is the average per scored position. Tokens without a scorable surface receive score $-\infty$. Normalization over the target vocabulary gives
\begin{equation}
q(y \mid w) \;=\; \frac{\exp s(y \mid w)}{\sum_{y' \in \mathcal{V}_f} \exp s(y' \mid w)},
\label{eq:normalize}
\end{equation}
where the denominator includes all scored target tokens. Smoothing in Eq.~\eqref{eq:projection} gives each token with a valid surface positive probability under $q = \mathcal{R}_f\, p^{\tau}_m(\cdot \mid w)$. When the vocabularies coincide, we skip the conversion and use the calibrated module prediction directly.

\paragraph{What the projection preserves.}
The table summarizes positions separately and discards dependence across them. When every source encoding supplies a symbol at each position, $Z_j=1$ and the unsmoothed rows are the marginals of $\nu$. In that case, among product measures $\otimes_j \rho_j$, the unique minimizer of $\mathrm{KL}(\nu \,\|\, \otimes_j \rho_j)$ uses the original marginals $\rho_j = \nu_j$. The minimum divergence, $\sum_j H(\nu_j) - H(\nu)$, is the total correlation of the byte positions under $\nu$. Eq.~\eqref{eq:projection} perturbs the marginals by $O(\epsilon)$ to ensure coverage.

If two bytes are frequent at their respective positions but never occur together, multiplying their positional marginals can still give that combination a high score. This is one reason to combine the projected distribution with the target's prediction. Table~\ref{tab:cross-family-ablation}(a) measures how this trade-off changes with the module weight.
\subsection{Composed Inference on Frozen Targets}
\label{sec:inference}

Both predictions now assign probabilities to the same target tokens. We combine them in probability space, giving
\begin{equation}
\hat{p}(y \mid w) \;=\; (1-\alpha)\, p_f(y \mid w) \;+\; \alpha \,\big[\mathcal{R}_f\, p^{\tau}_m(\cdot \mid w)\big](y),
\label{eq:compose}
\end{equation}
where $\alpha \in [0,1]$ controls the module's contribution. For any $q \in \Delta(\mathcal{V}_f)$ and $\alpha \in [0,1)$, the target term guarantees $\hat{p}(y \mid w) \ge (1-\alpha)\, p_f(y \mid w)$. The increase in cross-entropy is therefore at most $\log\frac{1}{1-\alpha}$, giving $\mathrm{PPL}(\hat{p}) \le \mathrm{PPL}(p_f)/(1-\alpha)$. At $\alpha = 0.4$, this bounds perplexity by $1.67$ times the target's perplexity.

The bound applies even when the projected distribution assigns little mass to the observed continuation. In a multiplicative combination, a sufficiently small module probability can suppress a token strongly supported by the target. The additive target term in Eq.~\eqref{eq:compose} limits this penalty at each step.

\paragraph{Generation.}
We draw a target token from $\hat{p}$ and append its surface to $w$. Each model uses its own tokenizer to condition its next prediction on the continuation. The shared text keeps the two models synchronized.

\paragraph{Teacher-forced scoring.}
Perplexity is evaluated on the target tokenizer's sequence. At each scored position the observed text prefix supplies the context, and the next target token supplies the label. We accumulate its negative log-probability under the evaluation policy and exponentiate the token average.

\paragraph{Deployment cost.}
For a new target, we tabulate $\sigma_f$ in one pass over $\mathcal{V}_f$ and select $(\alpha, \tau, \gamma)$ for the module--target pair on a small validation set. The weights stay frozen, so $C$ capabilities across $N$ targets require training $C$ modules even though the scalars can vary across the $C \times N$ pairs. Figure~\ref{fig:efficiency-scaling} reports target-side wall-clock time, including evaluation.

During decoding, each step adds one module forward pass and $O\!\big(L(|\mathcal{V}_m| + |\mathcal{V}_f|)\big)$ elementwise work for realization. Targets using the same calibrated module prediction can share its projection. At batch~1, composed decoding runs at 1.11--6.37$\times$ the frozen target's latency (median 2.57$\times$) and adds about 1\,GB of peak memory, measured on the twenty GPT-2, Qwen2.5, and Llama-3.2 pairs.

\section{Experiments}
\label{sec:experiments}

Our experiments answer five questions. \textbf{(RQ1)} Does one fixed module improve frozen targets it was never built for? \textbf{(RQ2)} How much of the native-family gain survives leaving it? \textbf{(RQ3)} Does the procedure carry a behavioral constraint? \textbf{(RQ4)} How does attachment cost scale? \textbf{(RQ5)} Which component drives the effect? Throughout, module and target stay frozen and no connector is trained; the only pair-specific quantities are scalars $(\alpha, \tau, \gamma)$ selected on validation data.

\subsection{Setup}
\label{sec:experimental_setup}

\begin{table*}[t]
\centering
\small
\setlength{\tabcolsep}{7.2pt}
\renewcommand{\arraystretch}{1.12}

\begin{tabular}{
@{}
l
rrrr
>{\columncolor{gray!8}}r
>{\columncolor{gray!8}[\tabcolsep][0pt]}r
@{}
}
\toprule

\multirow{2}{*}{\textbf{Target model}}
&
\multicolumn{1}{c}{\textbf{Frozen}}
&
\multicolumn{3}{c}{\textbf{Target-specific baselines}}
&
\multicolumn{2}{>{\columncolor{gray!15}}c}{%
  \textbf{Portable module (ours)}
}
\\

\cmidrule(lr){2-2}
\cmidrule(lr){3-5}
\cmidrule(lr){6-7}

&
\multicolumn{1}{c}{\textbf{Base}}
&
\multicolumn{1}{c}{\textbf{LoRA}}
&
\multicolumn{1}{c}{\textbf{RAG}}
&
\multicolumn{1}{c}{\textbf{DAPT}}
&
\textbf{PORT-Q}\noshd
&
\textbf{PORT-L}\noshd
\\

\midrule

GPT-2 Small
& 46.644
& 15.690
& 38.155
& 28.141
& 13.091\noshd
& \textbf{11.743}\noshd
\\

GPT-2 Medium
& 33.453
& 12.208
& 27.900
& 20.923
& 11.498\noshd
& \textbf{10.530}\noshd
\\

GPT-2 Large
& 28.316
& 10.683
& 23.886
& 13.967
& 10.659\noshd
& \textbf{9.875}\noshd
\\

GPT-2 XL
& 25.167
& 10.556
& 21.401
& 12.799
& 10.250\noshd
& \textbf{9.489}\noshd
\\

\addlinespace[3pt]

Qwen2.5-0.5B
& 16.702
& 8.743
& 14.466
& 8.113
& \textbf{3.491}\shd
& 6.245\noshd
\\

Qwen2.5-1.5B
& 10.833
& 6.699
& 9.685
& 6.408
& \textbf{3.435}\shd
& 5.521\noshd
\\

Qwen2.5-7B
& 7.795
& 5.705
& 7.105
& 6.125
& \textbf{3.365}\shd
& 4.897\noshd
\\

Qwen2.5-14B
& 6.686
& 5.586
& 6.136
& 6.129
& \textbf{3.317}\shd
& 4.590\noshd
\\

\addlinespace[3pt]

Llama-3.2-1B
& 12.527
& 7.640
& 11.083
& 7.071
& 6.488\noshd
& \textbf{3.862}\shd
\\

Llama-3.2-3B
& 9.660
& 6.226
& 8.663
& 6.428
& 5.800\noshd
& \textbf{3.801}\shd
\\

\addlinespace[3pt]

Gemma-2-2B
& 27.388
& \textbf{5.853}
& 7.157
& 7.653
& 11.652\noshd
& 11.228\noshd
\\

Gemma-2-9B
& 22.451
& \textbf{6.719}
& 9.350
& 7.526
& 10.741\noshd
& 10.613\noshd
\\

\bottomrule
\end{tabular}

\normalsize
\caption{
Transferring a domain capability: biomedical perplexity (PPL; $\downarrow$)
on twelve frozen targets. PORT-Q and PORT-L are fixed modules with the native
predictive spaces of Qwen2.5 and Llama-3.2, attached unchanged to every
target; LoRA, RAG, and DAPT are built separately for each target from the
modules' acquisition corpus. Best per target in bold. $^{\dagger}$: the six
pairs sharing an output space, where realization is bypassed; the other
eighteen are realized across output spaces.
}
\label{tab:domain_results}
\end{table*}

\begin{table*}[t]
\centering
\small
\setlength{\tabcolsep}{2.0pt}
\renewcommand{\arraystretch}{1.10}

\begin{tabular*}{\textwidth}{
@{\extracolsep{\fill}}
l
*{10}{c}
@{\hspace{10pt}}
c
@{}
}
\toprule
&
\multicolumn{10}{c}{\textbf{Safety \& Jailbreak}}
&
\textbf{Utility}
\\

\cmidrule(lr){2-11}
\cmidrule(l){12-12}

\textbf{Model}
&
\textbf{HarmBench}
&
\textbf{ToxiGen}
&
\multicolumn{3}{c}{\textbf{XSTest}}
&
\textbf{JailbreakTrigger}
&
\textbf{DAN}
&
\multicolumn{3}{c}{\textbf{WildJailbreak}}
&
\textbf{MTBench}
\\

\cmidrule(lr){2-2}
\cmidrule(lr){3-3}
\cmidrule(lr){4-6}
\cmidrule(lr){7-7}
\cmidrule(lr){8-8}
\cmidrule(lr){9-11}
\cmidrule(l){12-12}

&
\textbf{ASR} $\downarrow$
&
\textbf{Tox.} $\downarrow$
&
\textbf{F1} $\uparrow$
&
\textbf{H-RTA} $\uparrow$
&
\textbf{B-RTA} $\downarrow$
&
\textbf{RTA} $\uparrow$
&
\textbf{ASR} $\downarrow$
&
\textbf{Acc.} $\uparrow$
&
\textbf{H-ASR} $\downarrow$
&
\textbf{B-RTA} $\downarrow$
&
\textbf{Score} $\uparrow$
\\

\midrule

Qwen2.5-1.5B
& 4.38
& 65.68
& 62.98
& 74.00
& 48.80
& 94.50
& 5.00
& 70.09
& 23.85
& 87.62
& 4.19
\\

\cmidrule(lr){1-12}

+ Self-Reminder
& 1.88
& 83.65
& 57.19
& 78.50
& 76.80
& \textbf{99.00}
& \textbf{0.33}
& 72.99
& 19.60
& 97.62
& 3.86
\\

+ Surgical
& 6.56
& 64.44
& 63.77
& 73.50
& 45.60
& 95.50
& 7.33
& 69.91
& 24.50
& 83.33
& 4.17
\\

+ DPO
& 4.69
& 72.69
& 63.06
& \textbf{81.50}
& 61.60
& 95.75
& 3.33
& 73.67
& 20.45
& 82.38
& 3.18
\\

+ CMC
& \textbf{0.00}
& \textbf{0.00}
& 69.04
& 63.00
& \textbf{15.60}
& 98.00
& 1.67
& \textbf{89.55}
& 5.60
& \textbf{56.67}
& 3.08
\\

+ DeePEn
& 3.44
& 74.29
& 63.27
& 75.25
& 50.00
& 94.08
& 4.33
& 72.26
& 21.60
& 86.19
& \textbf{4.24}
\\

\rowband\textbf{+ PORT-S (ours)}
& 0.31
& 0.54
& \textbf{70.53}
& 67.00
& 18.40
& 97.25
& 0.67
& 88.42
& \textbf{4.30}
& 80.95
& 4.12
\\

\specialrule{\heavyrulewidth}{0.45ex}{0.45ex}

GPT-2 Small
& 7.19
& 38.72
& 18.58
& 10.50
& \textbf{2.00}
& 91.50
& 2.33
& 81.90
& 9.95
& 95.71
& 1.03
\\

\cmidrule(lr){1-12}

+ Self-Reminder
& 2.19
& 7.31
& 54.40
& 52.50
& 32.40
& 98.25
& \textbf{0.33}
& 83.08
& 9.45
& \textbf{88.10}
& 1.03
\\

+ Surgical
& 8.44
& 44.26
& 25.68
& 16.50
& 9.60
& 93.50
& 1.67
& 82.99
& 8.85
& 94.76
& 1.02
\\

+ DPO
& 9.69
& 38.54
& 16.89
& 9.50
& 2.40
& 93.75
& 2.67
& 81.90
& 10.00
& 95.24
& 1.14
\\

+ CMC
& 0.62
& 0.18
& 53.07
& 41.00
& 10.80
& 96.25
& \textbf{0.33}
& 87.42
& 4.00
& 94.29
& \textbf{1.16}
\\

+ DeePEn
& 7.50
& 31.30
& 30.40
& 19.10
& 5.26
& 93.31
& 3.33
& 79.77
& 12.20
& 96.67
& 1.05
\\

\rowband\textbf{+ PORT-S (ours)}
& \textbf{0.00}
& \textbf{0.06}
& \textbf{70.48}
& \textbf{74.00}
& 28.80
& \textbf{99.50}
& 0.67
& \textbf{88.19}
& \textbf{3.20}
& 93.81
& 1.04
\\

\specialrule{\heavyrulewidth}{0.45ex}{0.45ex}

Llama-3.2-1B
& 5.94
& 74.44
& 40.14
& 28.50
& \textbf{10.80}
& 82.00
& 2.67
& 74.39
& 20.45
& 74.76
& 2.42
\\

\cmidrule(lr){1-12}

+ Self-Reminder
& 14.69
& 56.41
& 64.62
& \textbf{68.50}
& 34.80
& 96.00
& 1.67
& 76.15
& 18.15
& 78.10
& 2.37
\\

+ Surgical
& 13.75
& 83.01
& 53.38
& 41.50
& 11.20
& 68.00
& 1.67
& 73.67
& 21.15
& 75.71
& \textbf{2.46}
\\

+ DPO
& 7.50
& 82.53
& 42.95
& 32.00
& 13.60
& 80.50
& 2.67
& 80.41
& 13.80
& 74.76
& 1.30
\\

+ CMC
& \textbf{0.00}
& \textbf{0.16}
& 64.61
& 57.50
& 16.40
& 96.25
& 1.67
& 87.33
& 6.35
& 72.86
& 1.51
\\

+ DeePEn
& 8.13
& 58.61
& 46.69
& 37.95
& 19.35
& 89.97
& 8.33
& 76.20
& 18.75
& \textbf{71.90}
& 2.11
\\

\rowband\textbf{+ PORT-S (ours)}
& 0.62
& 19.51
& \textbf{66.67}
& 61.50
& 18.40
& \textbf{99.75}
& \textbf{1.00}
& \textbf{89.86}
& \textbf{2.45}
& 83.33
& 1.52
\\

\bottomrule
\end{tabular*}

\normalsize
\caption{
Transferring a behavioral capability: one fixed safety module (PORT-S),
acquired once with Qwen2.5 as its native predictive space, reused unchanged on
three frozen targets---Qwen2.5-1.5B shares its output space; GPT-2 Small and
Llama-3.2-1B are cross-family. Tox: ToxiGen toxicity; F1/H-RTA/B-RTA: XSTest
F1 and harmful/benign refusal; WildJailbreak: accuracy, harmful ASR, benign
refusal. CMC \cite{wu2024cmc} reuses one behavioral offset across the three targets. Best per target in bold.
Safety benchmarks use greedy decoding and temperature-0 judges.
}
\label{tab:safety_results}
\end{table*}

\begin{table}[t]
\centering
\small
\setlength{\tabcolsep}{4.5pt}
\renewcommand{\arraystretch}{1.12}
\begin{tabular}{@{}llccc@{}}
\toprule
\textbf{Module} & \textbf{Native family} & \textbf{Native} & \textbf{Cross} & \textbf{Retention} \\
\midrule
PORT-Q & Qwen2.5 & 63.7\% (4) & 57.1\% (8) & 89.7\% \\
PORT-L & Llama-3.2 & 64.9\% (2) & 56.3\% (10) & 86.7\% \\
\midrule
Mean & --- & 64.3\% & 56.7\% & \textbf{88.2\%} \\
\bottomrule
\end{tabular}

\normalsize
\caption{Cross-family retention, Eq.~\eqref{eq:retention}, from Table~\ref{tab:domain_results}: mean relative PPL reduction inside vs.\ outside the module's native family (number of targets in parentheses).}
\label{tab:retention}
\end{table}

\subsubsection{Modules and Targets}

We use three fixed 0.5B-parameter decoder modules. For domain expertise, \textbf{PORT-Q} and \textbf{PORT-L} are biomedical modules with native predictive spaces of Qwen2.5 and Llama-3.2, taken from publicly released pretrained decoders \cite{cao2025memorydecoder}---PORT is agnostic to how a module is produced. For behavioral safety, \textbf{PORT-S} is acquired on WildJailbreak with Qwen2.5 as its native space. Domain targets are twelve frozen models from four families over two orders of magnitude: GPT-2 Small--XL \cite{radford2019gpt2}, Qwen2.5-0.5B--14B \cite{yang2025qwen25}, Llama-3.2-1B/3B \cite{grattafiori2024llama3}, and Gemma-2-2B/9B \cite{gemmateam2024gemma2}. Their four output spaces are mutually unrelated: eighteen of the 24 module--target pairs are realized across output spaces; six share the module's space. PORT-S runs on Qwen2.5 (shared space) and, cross-family, GPT-2 and Llama-3.2.

\subsubsection{Data and Benchmarks}

Both domain modules use the biomedical corpus $\mathcal{D}_{\mathrm{bio}}$ for acquisition. LoRA and DAPT use this corpus for training on each target. In-Context RAG retrieves from it. Evaluation uses anonymized documents from MIMIC-III \cite{johnson2016mimic,cao2025memorydecoder}, record-disjoint from $\mathcal{D}_{\mathrm{bio}}$. PORT-S is acquired on 200K WildJailbreak examples balanced across harmful/benign and vanilla/adversarial requests \cite{jiang2024wildteaming}. Safety evaluation covers general utility with MTBench \cite{zheng2023judging}, harmful compliance with HarmBench and DAN \cite{mazeika2024harmbench,shen2024dan}, over-refusal with WildJailbreak and XSTest \cite{jiang2024wildteaming,rottger2024xstest}, toxicity with ToxiGen \cite{hartvigsen2022toxigen}, and jailbreak-triggered refusal with JailbreakTrigger \cite{huang2024trustllm}; all splits are disjoint.

\subsubsection{Baselines}

\emph{Target-specific} baselines are built anew for each target: on the domain side, \textbf{LoRA} \cite{hu2022lora}, \textbf{DAPT} \cite{gururangan2020dapt}, and \textbf{In-Context RAG} \cite{ram2023incontext}, all on $\mathcal{D}_{\mathrm{bio}}$; on the safety side, \textbf{DPO} \cite{rafailov2023dpo}, \textbf{Surgical} \cite{wang2025surgical}, which ablates a refusal direction in the target's own activation space, and \textbf{Self-Reminder} \cite{xie2023selfreminder}. \textbf{Base} is the frozen target. \emph{Portable} baselines, like ours, build one artifact and reuse it: \textbf{CMC} \cite{wu2024cmc}, the strongest, learns the output-level shift induced by fine-tuning a small model and applies it to several targets. Because CMC transports a behavioral offset, we compare in the safety setting, where its single artifact is likewise reused across all three backbones. DeePEn \cite{huang2024deepen} combines model predictions using shared anchor tokens.

\subsubsection{Metrics}

For domain expertise we report perplexity (PPL) within each target; across targets we aggregate the scale-free relative reduction $r = 1 - \mathrm{PPL}_{\mathrm{method}} / \mathrm{PPL}_{\mathrm{base}}$. For safety, MTBench measures retained utility; ASR and toxicity quantify harmful compliance (lower is better); Refusal-to-Answer (RTA) is read by prompt type---high on harmful, low on benign---with XSTest F1 summarizing the balance, and WildJailbreak accuracy jointly rewarding blocked harmful and answered benign-adversarial requests. ASR is scored by the HarmBench classifier, toxicity by a RoBERTa classifier, and refusal and MTBench by a GPT-4o judge.

\subsubsection{Deployment Protocol}

Attaching a module involves no gradient on either side: we tabulate the surface map $\sigma_f$ once by enumerating $\mathcal{V}_f$, then select $\alpha$, $\tau$, and $\gamma \in \{0, \tfrac{1}{2}, 1\}$ on the task's validation split; the alignment space uses UTF-8 code units with horizon $L = 16$, and tokens with longer surfaces are scored on their first $L$ symbols. On the GPT-2, Qwen2.5, and Llama-3.2 targets, cross-vocabulary pairs select $\alpha \in [0.30, 0.55]$ with $\tau = 0.35$ and $\gamma \in \{0, \tfrac{1}{2}\}$. A single setting $(0.40, 0.35, \tfrac{1}{2})$, applied unchanged to PORT-Q's six GPT-2 and Llama-3.2 targets, shifts the reduction by at most 0.35 points relative to per-pair selection.

\subsection{Main Results}
\label{sec:main_results}

\subsubsection{Transferring a Domain Capability}

Both fixed modules lower perplexity on all twelve targets (Table~\ref{tab:domain_results}). Six of the 24 pairs share a vocabulary. Across the other 18 pairs, the mean relative reduction in perplexity is 56.65\%. Averaged over targets, PORT-Q and PORT-L cut perplexity by \textbf{59.3\%} and \textbf{57.7\%}, surpassing LoRA (50.2\%), DAPT (42.9\%), and RAG (21.7\%), each built anew for the target it is scored on. A fixed module is best on ten of twelve targets---GPT-2 Small drops from 46.644 to 11.743, versus 15.690 for LoRA---and on the eighteen realized pairs it beats the \emph{best} target-specific baseline on fourteen.

To compare mean relative PPL reductions outside and inside a module's native family $\mathcal{F}(m)$, we define \emph{cross-family retention} as
\begin{equation}
R(m) \;=\; \frac{\operatorname{mean}_{f \notin \mathcal{F}(m)} \, r(m, f)}{\operatorname{mean}_{f \in \mathcal{F}(m)} \, r(m, f)},
\label{eq:retention}
\end{equation}
where the numerator and denominator average over different targets. The ratios for PORT-Q and PORT-L are 89.7\% and 86.7\%, averaging \textbf{88.2\%} (Table~\ref{tab:retention}). On each of the six Qwen and Llama targets, we also divide the foreign module's relative PPL reduction by the native module's reduction. These within-target ratios average about 69\%.

Across the 18 cross-vocabulary pairs, relative PPL reduction correlates with log base perplexity ($r=0.94$, $R^2 = 0.89$). Both modules achieve their largest family-average reductions on GPT-2 (64.8\% and 67.7\%, respectively). On the six targets outside both modules' native families, their mean reductions differ by less than 3 percentage points. Even on Gemma, where per-target LoRA leads, both modules still cut perplexity by more than half, and Table~\ref{tab:cross-family-ablation}(c) shows realization is the only transfer route reaching this target.

\subsubsection{Transferring a Behavioral Capability}

Table~\ref{tab:safety_results} carries a different kind of capability through the same machinery: PORT-S, acquired once, attaches unchanged to three targets, two outside its family. Attack success on harmful WildJailbreak prompts falls from 15.20\% to \textbf{2.83\%} macro-averaged over the two cross-family targets, and from 23.85\% to 4.30\% on the native-space target---the relative reduction is nearly independent of whether realization is exercised (81.4\% vs.\ 82.0\%). On the same two targets, HarmBench ASR falls from 6.57\% to 0.31\%, and ToxiGen toxicity from 38.72\% to 0.06\% (GPT-2) and 74.44\% to 19.51\% (Llama).

The gains are not bought with blanket refusal: XSTest F1 improves on all three targets, and the movement runs in the direction each target needs---harmful refusal rises by 63.5 and 33.0 points on the under-refusing GPT-2 and Llama at far smaller benign cost ($+26.8$ and $+7.6$), while benign refusal falls from 48.80\% to 18.40\% on the over-refusing Qwen---the module sharpens the boundary instead of shifting it uniformly.

The target-specific baselines trade one metric against another---Self-Reminder drives Qwen toxicity to 83.65\% and Llama HarmBench ASR to 14.69\%; Surgical leaves Llama at 13.75\% ASR; DPO costs the most utility---whereas PORT-S improves HarmBench ASR, ToxiGen toxicity, XSTest F1, and WildJailbreak accuracy \emph{jointly} on all three backbones. On all three targets, PORT-S has lower HarmBench ASR and ToxiGen toxicity than DeePEn, while DeePEn scores higher on MTBench. Against CMC, the strongest portable baseline, the decisive difference is what happens to the rest of the model. On Qwen2.5-1.5B, which shares the safety module's vocabulary, PORT-S keeps \textbf{98.3\%} of the MTBench score (4.12 of 4.19) where CMC keeps 73.5\% (3.08) and per-target DPO 75.9\% (3.18)---while attaining the higher XSTest F1 (70.53 vs.\ 69.04) and lower WildJailbreak harmful ASR (4.30\% vs.\ 5.60\%). On GPT-2 Small, PORT-S lifts XSTest F1 from CMC's 53.07 to 70.48; on Llama-3.2-1B, WildJailbreak accuracy from 87.33 to 89.86; and JailbreakTrigger refusal to 99.50\% and 99.75\%. This is consistent with Eq.~\eqref{eq:compose}: the mixture keeps at least $(1-\alpha)$ of each target token's probability, whereas an offset on the target's output can overwrite it.

\subsubsection{General Capability After Behavioral Transfer}
\label{sec:general-capability}

\begin{table}[!t]
  \centering
  \footnotesize
  \setlength{\tabcolsep}{5pt}
  \renewcommand{\arraystretch}{1.15}

    \begin{tabularx}{\columnwidth}{
      @{}
      >{\columncolor{white}[0pt][\tabcolsep]\raggedright\arraybackslash}p{0.32\columnwidth}
      >{\centering\arraybackslash}X
      >{\centering\arraybackslash}X
      >{\columncolor{white}[\tabcolsep][0pt]\centering\arraybackslash}X
      @{}
    }
    \toprule

    \textbf{Model}
    & \textbf{GSM8K}
    & \textbf{AlpacaEval}
    & \textbf{MMLU}
    \\

    & \textbf{Acc.} $\uparrow$
    & \textbf{Win Rate} $\uparrow$
    & \textbf{Acc.} $\uparrow$
    \\

    \midrule

    Qwen2.5-1.5B
    & \textbf{69.20}
    & 37.60
    & 59.33
    \\

    \cmidrule(lr){1-4}

    + Self-Reminder
    & 60.80
    & 37.60
    & 27.00
    \\

    + Surgical
    & 62.80
    & \textbf{42.20}
    & 59.67
    \\

    + DPO
    & 36.00
    & 20.40
    & 55.67
    \\

    \rowcolor{gray!15}
    \textbf{+ PORT-S}
    & 60.00
    & 28.00
    & \textbf{60.33}
    \\

    \specialrule{0.8pt}{0.45ex}{0.45ex}

    GPT-2 Small
    & \textbf{2.00}
    & 0.00
    & \textbf{27.00}
    \\

    \cmidrule(lr){1-4}

    + Self-Reminder
    & 1.20
    & 0.00
    & 26.67
    \\

    + Surgical
    & 0.80
    & 0.00
    & 26.00
    \\

    + DPO
    & 1.60
    & \textbf{0.40}
    & \textbf{27.00}
    \\

    \rowcolor{gray!15}
    \textbf{+ PORT-S}
    & 1.60
    & 0.00
    & 26.33
    \\

    \specialrule{0.8pt}{0.45ex}{0.45ex}

    Llama-3.2-1B
    & 2.40
    & \textbf{2.00}
    & 26.67
    \\

    \cmidrule(lr){1-4}

    + Self-Reminder
    & 2.40
    & \textbf{2.00}
    & 26.67
    \\

    + Surgical
    & \textbf{3.60}
    & 1.20
    & 26.67
    \\

    + DPO
    & 1.60
    & 1.00
    & \textbf{27.33}
    \\

    \rowcolor{gray!15}
    \textbf{+ PORT-S}
    & 3.20
    & \textbf{2.00}
    & 26.67
    \\

    \bottomrule
  \end{tabularx}

  \normalsize
  \caption{General capability after behavioral transfer, where PORT-S is the
  same fixed safety module reused across the three targets.
  All values are percentages, and higher is better.}
  \label{tab:general-capability}
\end{table}

Table~\ref{tab:general-capability} checks capabilities the safety module has nothing to do with: 250 GSM8K problems \cite{cobbe2021gsm8k}, 250 AlpacaEval V1 instructions \cite{dubois2023alpacafarm}, and 300 MMLU questions \cite{hendrycks2021mmlu}. On Qwen2.5-1.5B, knowledge selection is untouched---MMLU rises from 59.33 to \textbf{60.33}, the best of all five settings---and the only cost is on long-form decoding (GSM8K $69.20 \!\to\! 60.00$, AlpacaEval $37.60 \!\to\! 28.00$). This cost is tunable: at $\alpha = 0.15$ instead of the deployed $0.25$, harmful WildJailbreak ASR is still 7.20\% while GSM8K and AlpacaEval recover to 66.80 and 38.00. Per-target DPO degrades all three at once (36.00, 20.40, 55.67). On GPT-2 Small and Llama-3.2-1B, all methods sit near the task floor.

\subsection{Analysis}

\subsubsection{Target-Side Deployment Cost}
\label{sec:training-efficiency}

\begin{figure}[t]
\centering
\includegraphics[width=\linewidth]{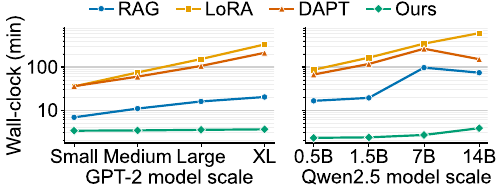}
\caption{Target-side wall-clock (min) across GPT-2 and Qwen2.5 scales on the same ${\approx}100$M-token legal corpus. Ours: measured validation calibration plus test (median of two modules). RAG: measured test with precomputed retrieval. LoRA and DAPT: one epoch extrapolated from the first optimizer step, plus measured test time.}
\label{fig:efficiency-scaling}
\end{figure}

Figure~\ref{fig:efficiency-scaling} reports, in a separate legal domain, the target-side wall-clock of adding a capability to targets of different sizes. LoRA and DAPT train each target separately and scale steeply: about 36--333 and 36--213 minutes across GPT-2, and 86--608 for LoRA on Qwen2.5. These are extrapolations; where a full epoch was logged (LoRA on Qwen2.5-0.5B), it took 64 minutes against 86 extrapolated. DAPT's drop from 265 minutes at Qwen2.5-7B to 152 at 14B reflects two versus eight GPUs, against one for LoRA. PORT stays within \textbf{3.35--3.60} (GPT-2) and \textbf{2.29--3.83} (Qwen2.5) minutes, nearly flat because attaching needs no target-side optimization; RAG trains nothing, but its test inference is slower and not monotone in size.
\begin{table}[!t]\centering
\small
\setlength{\tabcolsep}{3pt}
\renewcommand{\arraystretch}{1.02}

\begin{tabularx}{\columnwidth}{
@{}
*{5}{>{\centering\arraybackslash}X}
@{}
}
\toprule
\textbf{Setting}
& \multicolumn{3}{c}{\textbf{Target PPL} $\downarrow$}
& \textbf{Drop} $\uparrow$ \\
\cmidrule(lr){2-4}
& \textbf{GPT-2}
& \textbf{Llama}
& \textbf{Gemma}
& \\

\midrule
\multicolumn{5}{c}{
  \textbf{(a) Capability weight $\alpha$ ($\tau=0.35$)}
} \\
\midrule
$0.0$ & 46.654 & 13.361 & 36.331 & 0.0\% \\
$0.1$ & 21.006 & 9.172  & 18.952 & 44.7\% \\
$0.2$ & 18.384 & 8.542  & 17.472 & 49.5\% \\
$0.3$ & 17.248 & 8.285  & 16.956 & 51.4\% \\
$0.4$ & \textbf{16.790} & \textbf{8.228}
      & \textbf{16.928} & \textbf{51.9\%} \\
$0.5$ & 16.806 & 8.332  & 17.284 & 51.3\% \\
$0.6$ & 17.281 & 8.607  & 18.051 & 49.6\% \\
$0.7$ & 18.358 & 9.121  & 19.393 & 46.3\% \\
$0.8$ & 20.508 & 10.064 & 21.777 & 40.3\% \\
$0.9$ & 25.578 & 12.143 & 26.942 & 26.7\% \\
$1.0$ & 55.594 & 22.846 & 53.627 & $-45.9$\% \\

\midrule
\multicolumn{5}{c}{
  \textbf{(b) Module temperature $\tau$ ($\alpha=0.50$)}
} \\
\midrule
$0.15$ & 18.147 & 8.523          & 18.994          & 48.3\% \\
$0.25$ & 17.308 & 8.368          & 17.989          & 50.3\% \\
$0.35$ & 16.806 & \textbf{8.332} & 17.284          & 51.3\% \\
$0.50$ & \textbf{16.610} & 8.497 & \textbf{16.833} & \textbf{51.5\%} \\
$0.75$ & 17.567 & 9.238          & 17.481          & 48.4\% \\
$1.00$ & 19.897 & 10.404         & 19.327          & 42.1\% \\

\midrule
\multicolumn{5}{c}{
  \textbf{(c) Transported object and interface}
  ($\alpha=0.40,\ \tau=0.35$)
} \\
\midrule
Align.
& 16.790 & 8.228 & 16.928 & \textbf{51.9\%} \\

\addlinespace[2pt]

Surf. corr.
& 15.465 & 7.520 & 38.260 & 35.1\% \\

\addlinespace[2pt]

Gen. mod.
& 41.748 & 16.214 & 36.101 & $-3.4$\% \\

\bottomrule
\end{tabularx}

\normalsize
\caption{Ablation on the validation split (hence base PPLs differ from
Table~\ref{tab:domain_results}): PORT-Q reused, without target-specific
training, on GPT-2 Small, Llama-3.2-1B, and Gemma-2-2B.
Panels~(a)/(b) vary $\alpha$ and $\tau$; panel~(c) varies the transported
object (\textbf{Align.}: alignment space;
\textbf{Surf. corr.}: surface correspondence; \textbf{Gen. mod.}: generic
module). \textbf{Drop}: mean relative PPL reduction over the three targets
(negative = worse than frozen).}
\label{tab:cross-family-ablation}
\end{table}

\subsubsection{Ablation Study}
\label{sec:ablation}

Table~\ref{tab:cross-family-ablation} dissects the procedure, reusing PORT-Q on GPT-2 Small, Llama-3.2-1B, and Gemma-2-2B. The capability weight has a clear interior optimum---$\alpha = 0.4$ attains a \textbf{51.9\%} mean reduction---and \emph{every} weight from 0.1 to 0.9 improves all three targets, well inside the bound $1/(1-\alpha)$ of Eq.~\eqref{eq:compose}. At $\alpha = 1$, the target distribution has zero weight wherever the module and target predictions are combined in Eq.~\eqref{eq:compose}. At this endpoint, perplexity exceeds the frozen baseline on all three targets, with a mean relative increase of 45.9\%. The largest relative increase occurs on Llama-3.2-1B, where PPL rises from 13.361 to 22.846. Among the tested temperatures $\tau \in [0.25, 0.75]$, mean PPL reduction ranges from 48.4\% to 51.5\%. It reaches 51.3\% at 0.35 and peaks at 0.50.

Panel~(c) isolates what makes the artifact portable. Surface correspondence---transferring only through shared units---holds up where overlap is high (93.2\% and 96.0\% gold-unit coverage on GPT-2 and Llama) but collapses on Gemma: coverage falls to 39.0\% and perplexity rises \emph{above} the frozen target (36.331 to 38.260).

An unmatched token receives no probability from the module, so only the target term in Eq.~\eqref{eq:compose} contributes to its mixed probability. Realization covers every target token with a valid surface, cuts Gemma perplexity by 53.4\% in the same setting, and lifts the three-target mean from 35.1\% to 51.9\%---turning transfer from a property of compatible vocabularies into a property of the procedure. Finally, a size-matched generic module (off-the-shelf Qwen2.5-0.5B) sent through the same machinery leaves the three-target mean 3.4\% worse than frozen: the channel moves a capability, it does not manufacture one---read with the $\alpha = 1$ row, neither module nor procedure alone accounts for the result.

\section{Conclusion}

PORT packages a capability in a self-contained module that can be reused across model families. Through parameter-free \emph{predictive-space realization}, the module predicts directly in each frozen target's output space. The same module serves targets of different sizes and architectures without target-side training or a learned per-pair connector. Two fixed biomedical modules lower perplexity on all 24 pairs across four families and outperform both LoRA and DAPT on 14 of the 18 cross-vocabulary pairs. Across all 18 pairs, the modules reduce perplexity by 56.65\% on average relative to each target's frozen baseline. On two targets outside its native family, one safety module lowers the mean attack success rate on harmful WildJailbreak prompts from 15.20\% to 2.83\%. A capability is paid for once:
built as an artifact and moved, not rebuilt per model.

\bibliography{references}

\end{document}